\pdfoutput=1
\documentclass[10pt,twocolumn,letterpaper]{article}
\usepackage[pagenumbers]{cvpr}
\usepackage{graphicx}
\graphicspath{{figs/}}
\usepackage{amsmath}
\usepackage{amssymb}
\usepackage{booktabs}
\usepackage{enumitem}
\usepackage{xcolor}

\definecolor{cvprblue}{rgb}{0.21,0.49,0.74}
\usepackage[pagebackref,breaklinks,colorlinks,allcolors=cvprblue]{hyperref}

\newif\ifieeenotice
\ieeenoticefalse

\title{Measuring the Model, Not the Drive: How Well Do Open-Loop Metrics Predict Closed-Loop Driving Robustness under Visual Degradations?}

\author{Shayok Bagchi\\
West Lafayette Jr./Sr.\ High School
\and
Abrar Majeedi\\
Amazon
\and
Yin Li\\
University of Wisconsin-Madison}

\begin{document}
\maketitle
\begin{abstract}
Robustness of driving policies to camera corruption is usually reported open loop: corrupt a frame and measure how far the prediction moves. Closed-loop evaluation is mature but expensive, and to our knowledge the two have not been compared for the same policy under the same corruptions. We make that comparison for DriveMoE, a mixture-of-experts vision-language-action (VLA) model. We execute 130 closed-loop Bench2Drive runs in CARLA, covering ten routes under a clean condition and four camera corruptions at three severities, and replay the frames captured on the clean runs through the same model open loop with identical per-frame corruption seeds (6,298 frame evaluations). The open-loop quantity, the displacement of the predicted waypoints from the model's own clean prediction, measures sensitivity and not task error. It increases with severity in every corruption family, but it is small in physical terms: 0.7 to 5.2\,cm on average and up to 15.2\,cm at the 95th percentile. Closed loop, the paired change in Driving Score against each route's clean run lies between $-3.85$ and $+10.73$ points across the twelve corrupted conditions, and every 95\% confidence interval contains zero. With one run per cell the design resolves only mean changes of about 23 points, and the clean runs of one route span 64 points, so the result bounds the effect of corruption and does not establish that the policy is robust. TCP, whose predictions move by 0.47 to 1.22\,m under the same corruptions, scores below DriveMoE on matched cells and loses Driving Score at the highest severity. An open-loop corruption score should therefore be reported in physical units and read as a measure of the model. A claim about closed-loop driving requires closed-loop runs with repeated seeds.
\end{abstract}

\section{Introduction}
\label{sec:intro}

Robustness of end-to-end driving policies to visual corruption is typically evaluated in an open-loop setting. Frames are collected from clean driving logs, synthetic corruptions such as noise, blur, or weather are applied, and the change in the predicted trajectory or control output relative to the clean prediction is reported per frame and averaged over the dataset~\cite{xie2025drivebench,guo2026robustness}. This protocol is inexpensive and deterministic, and it is the basis for most existing corruption benchmarks in driving. However, it evaluates the policy on a fixed sequence of observations, whereas a deployed policy observes the consequences of its own actions. A transient prediction error may be corrected within a few control steps with no effect on the route outcome, or it may move the vehicle into a state from which subsequent observations are progressively harder to act on. Open-loop metrics do not distinguish between these cases, and it is therefore unclear whether the per-frame degradation they measure corresponds to any change in closed-loop driving performance.

Closed-loop evaluation of driving policies is well established. Benchmarks such as Bench2Drive~\cite{jia2024bench2drive} execute the policy in the CARLA simulator~\cite{dosovitskiy2017carla} over standardized routes and score the resulting drive on route completion and infractions. Prior work on planning has shown that open-loop trajectory metrics on clean data can rank methods differently from closed-loop execution~\cite{codevilla2018offline,zhai2023rethinking,li2024ego,dauner2023parting}. Corruption robustness, however, has largely remained an open-loop question, and closed-loop benchmarks are run on clean input. Concurrent work has begun to report closed-loop scores under deployment perturbations~\cite{zhang2026bench2drive}, but the open-loop and closed-loop measurements have not been compared for the same policy under the same corruptions, so the extent to which the inexpensive proxy predicts the expensive outcome is unknown. We do not argue that open-loop evaluation should be abandoned. It is orders of magnitude cheaper than closed-loop execution and remains the only practical way to sweep large corruption spaces. The question we address is where it can be trusted.

\begin{figure}[t]
  \centering
  \includegraphics[width=1.0\linewidth]{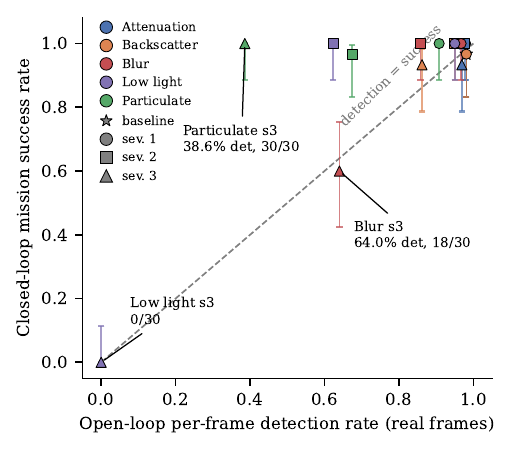}\vspace{-1em}
  \caption{\textbf{Open-loop metric does not predict closed-loop mission success in underwater visual navigation. We ask whether a similar discrepancy arises for autonomous driving policies.} Each point is one corruption condition (5 degradations $\times$ 3 severities plus baseline; $n=30$ missions each, Wilson 95\% intervals) from our closed-loop harness~\cite{scuba2026}; the dashed diagonal is where a perfect open-loop proxy would place every point. Errors occur in both directions: severe particulate noise succeeds 30/30 at 38.6\% detection while severe blur fails 12/30 at 64.0\%, and Pearson $r=0.78$ over all 16 conditions falls to $0.27$ once the single catastrophic condition (severe low light, 0/30) is excluded. These missions last tens of seconds on a detector-plus-PID controller; the present paper asks whether the same disconnect holds for a learned driving policy over routes lasting minutes.}
  \label{fig:underwater_prelim}\vspace{-1.2em}
\end{figure}

Two observations motivate the study. The \textit{first} comes from our preliminary work in underwater visual navigation~\cite{scuba2026}, where we built a closed-loop harness coupling an ArduSub autopilot to a physics and rendering backend with a BlueROV2-class vehicle~\cite{orca4}, a YOLO detector~\cite{yolov8} trained on real pool imagery, and a PID visual-servoing controller, and ran 480 target-approach missions across a baseline and five degradations at three severities. In that setting, per-frame detection rate was a poor predictor of mission success (Fig.~\ref{fig:underwater_prelim}). The apparent correlation of $r=0.78$ across the 16 conditions fell to $0.27$ when a single catastrophic condition was removed, the rank correlation was indistinguishable from zero, and the errors occurred in both directions. This system was simple, had no learned control component, and completed each mission in tens of seconds. The \textit{second} observation concerns the structure of the driving task. A Bench2Drive route passes through scenarios of varying difficulty and is scored on a composite that penalizes collisions, traffic infractions, and failure to maintain speed, so a perception error has more distinct ways to reach the outcome than in a single-target approach. If those errors compound over a route, the closed-loop outcome should fall faster than the per-frame score suggests; if the control loop absorbs them, it should fall more slowly or not at all. Either result is informative.

We test this on DriveMoE~\cite{yang2026drivemoe}, a sparse mixture-of-experts vision-language-action (VLA) model, under four camera corruptions (Gaussian noise, motion blur, fog, and brightness) at three severities each, on ten Bench2Drive routes. Corruption realizations are fixed by deterministic per-frame seeding and applied identically in the closed-loop and open-loop settings. In the closed-loop setting the policy drives every route once per condition with the corrupted camera stream, 130 runs in all. In the open-loop setting the frames captured on the clean runs are replayed through the model with and without corruption, and the displacement of the predicted waypoints from the clean prediction is measured. The two evaluations differ only in whether the control loop is closed. We also evaluate the TCP baseline~\cite{wu2022trajectory} on matched cells, as a policy with a much larger open-loop response.

Our \textit{key findings} are as follows.
\begin{enumerate}[leftmargin=*,itemsep=2pt,topsep=2pt]
  \item \textbf{The open-loop response is ordered by severity but small in physical units.} For DriveMoE, the mean displacement of predicted waypoints from the clean prediction grows with severity in every corruption family, by factors of 2.1 to 6.5 between the lowest and the highest severity. In absolute terms it stays between 0.7 and 5.2\,cm, with a 95th percentile of at most 15.2\,cm. The quantity measures how far the output moves. It does not measure whether the moved output is worse.
  \item \textbf{Closed-loop Driving Score shows no detectable change, and we state how much change the design could detect.} The mean paired difference from clean lies between $-3.85$ and $+10.73$ points across the twelve corrupted conditions. Every 95\% confidence interval contains zero, with half-widths of 8 to 21 points, and across 115 (route, condition) cells the correlation between open-loop displacement and closed-loop change is $r=0.04$. With one run per cell, the design has 80\% power only for a mean change of about 23 points. We therefore report a bound on the effect of corruption and make no claim that the policy is robust.
  \item \textbf{Outcome varies with the route far more than with the condition, and part of that variation is run-to-run noise.} Route identity accounts for 61\% of the variance in Driving Score over the 130 runs and the corruption condition for 2\%. Four parking and static routes score 70 or 100 in every condition, and nearly all variation comes from six interaction-dense routes. On one of these, five repeated clean runs span 60 to 100, against 36 for the clean run of the main grid. The route grouping was made after seeing the results, so we treat it as a hypothesis for later work.
  \item \textbf{A second policy with a much larger open-loop response does lose Driving Score.} Under the same corruption realizations, TCP's predictions move by 0.47 to 1.22\,m, so that even its smallest condition mean is about nine times DriveMoE's largest, and on three static routes its Driving Score falls at the highest severity in three of the four corruption families. On 22 matched (route, corruption, severity) cells, DriveMoE scores at or above TCP in 21.
\end{enumerate}

A per-frame corruption score, then, is a well-defined measurement of the model. Its physical scale deserves as much attention as its ordering, and without closed-loop runs it does not support a claim about closed-loop driving.

\section{Background and Related Work}
\label{sec:related}

\noindent\textbf{End-to-end and vision-language-action driving policies.}
Driving policies have moved from modular stacks to end-to-end models
that map sensor input to a plan or to control. TCP~\cite{wu2022trajectory}
is an early representative baseline that fuses predicted trajectory
with a control signal from a single front camera.
UniAD~\cite{hu2023uniad} and VAD~\cite{jiang2023vad} are representative
of the current vision-only generation, taking multi-camera input,
building a bird's-eye-view representation~\cite{ma2024vision}, and decoding a trajectory,
with VAD replacing dense rasterized maps by vectorized agent and map
tokens for a lighter, faster planner.
A more recent line brings language
into the loop. Vision-language-action (VLA) policies for driving, such
as DriveLM~\cite{sima2024drivelm}, LMDrive~\cite{shao2024lmdrive},
DriveVLM~\cite{tian2024drivevlm}, and EMMA~\cite{hwang2024emma}, build
on a pretrained vision-language backbone and either emit trajectories
directly or reason in text before acting, with the aim of better
long-tail behavior and instruction following than a vision-only planner
provides. The same recipe underlies vision-language navigation
in indoor settings~\cite{anderson2018vln,wei2026ground}, where an agent follows a language instruction through a sequence of observations it partly
determines; driving VLAs inherit the closed-loop character of that task
along with the backbone. DriveMoE~\cite{yang2026drivemoe} is the current
frontier of this line: a sparse mixture-of-experts VLA that routes each
frame through a scene expert (which cameras to attend to) and a skill
expert (which specialized trajectory decoder to use).
In this paper, we evaluate DriveMoE as the primary policy and TCP as a matched baseline, so that the open/closed comparison is made on two architectures that differ in backbone, input handling, and inference cost.

\medskip
\noindent\textbf{Open-loop corruption benchmarking.}
Corruption robustness for driving models has been measured almost
entirely open loop. DriveBench scores vision-language driving models per
frame against a fixed QA benchmark under fifteen corruption types,
spanning weather and lighting, sensor failures, motion blur, and
transmission errors, and finds most models insensitive to
them: performance under corruption tracks clean-image performance
closely, a pattern the authors attribute to reliance on language priors
rather than visual grounding~\cite{xie2025drivebench}. A metric that
does not respond to visual corruption cannot show that a policy handles it.
Closed-loop robustness evaluation, by contrast, already exists for VLA
policies outside driving: \citet{guo2026robustness} and
\citet{xie2026strong} both evaluate VLA robustness to multi-modal
perturbation on robot-manipulation benchmarks (LIBERO~\cite{liu2023libero}), scoring task
success over full rollouts rather than isolated frames. For driving,
concurrent work has begun to report closed-loop scores under deployment
perturbations~\cite{zhang2026bench2drive}, but the open-loop and
closed-loop measurements have not been placed side by side for the same
policy under the same corruption realizations.

\medskip
\noindent\textbf{Closed-loop driving evaluation.}
A separate, more mature line of work evaluates driving policies closed
loop, letting them act in simulation and scoring the resulting routes
rather than any single frame's prediction. Earlier CARLA-based
evaluation~\cite{prakash2021multi} ran policies on a handful of fixed
long routes (\eg Town05Long and Longest6) and reported a single
driving-score number, a protocol with known high variance from
unsmoothed metrics and route-level randomness. Bench2Drive replaces this
with a disentangled, multi-ability protocol: 220 routes built from 44
interactive scenarios (cut-ins, overtaking, detours) across 23 weather
conditions and 12 towns, scored by Success Rate (whether the vehicle
reaches its destination without an infraction) and Driving Score
(percentage of the designated route completed before termination,
weighted by an infraction penalty)~\cite{jia2024bench2drive,
dosovitskiy2017carla}. Weather varies as part of route diversity, but no
synthetic sensor-level corruption, such as blur, noise, or occlusion, is
applied: the benchmark measures driving competence across
scenario types, not robustness to degraded input. Corruption
benchmarking and closed-loop driving evaluation therefore examine the
same class of policies along two axes that, to date, have not been run
together on one model.

\medskip
\noindent\textbf{The open-loop/closed-loop gap in driving.}
That open-loop planning metrics can mislead is itself an established
result in driving, on clean input. \citet{codevilla2018offline} showed
that offline prediction error correlates only weakly with closed-loop
driving success in CARLA. Subsequent work found that nuScenes~\cite{caesar2020nuscenes} open-loop
$L_2$ error is dominated by ego-status leakage and rewards trivially simple
planners~\cite{zhai2023rethinking, li2024ego}, and that a planner's
open-loop rank can invert once it is asked to
drive~\cite{dauner2023parting}. Pseudo-simulation benchmarks such as
NAVSIM~\cite{dauner2024navsim} were introduced to recover some
closed-loop sensitivity without the cost of full simulation, which is
only informative if the gap is small over short horizons and grows with
the distance the policy must cover on its own predictions. Most recently,
\citet{wang2026openloop} pair published NAVSIM open-loop scores with
Bench2Drive closed-loop scores across methods and ask which open-loop
sub-metrics track closed-loop performance, a comparison across methods
rather than a controlled change to one model's input. These studies
establish that open and closed loop can disagree; none of them applies
visual corruption, which we do in this study.

\medskip
\noindent\textbf{Mixture-of-experts routing under input shift.}
Mixture-of-experts driving policies add a further axis: routing itself
might be sensitive to the same corruption that degrades perception.
DriveMoE~\cite{yang2026drivemoe} routes each frame through two separate
expert systems, a scene-expert router that selects a subset of camera
views per timestep and a skill-expert router that replaces the
trajectory decoder's feedforward layers with a bank of specialized
experts, activating the top three of seven at each layer. The paper's
own robustness claims are about long-tail driving behavior and avoiding
mode averaging across skills; whether routing stays stable when the
input itself is corrupted is not addressed. Outside driving, there is
direct evidence that mixture-of-experts routing decisions shift under
input perturbation: for vision mixture-of-experts models under
adversarial attack, a substantial fraction of expert selections change
from layer to layer, quantified as a drop in overlap between pre-attack
and post-attack expert sets~\cite{puigcerver2022adversarial}. Whether
the same instability shows up in a driving policy's own routing, and
whether it tracks the routes that fail, has not been tested. We do not
test it here either, and return to it in Sec.~\ref{sec:conclusion}.

\medskip
\noindent\textbf{Closed-loop evaluation in other embodied domains.}
The same open-loop default holds outside driving, and in some domains
more strongly. Underwater navigation benchmarking in particular collects
degraded imagery, applies detectors or enhancement networks, and reports
per-frame mean average precision~\cite{chen2025underwater,
wang2023enhancement}; the handful of closed-loop underwater results are
end-to-end scorecards for specific systems~\cite{lin2024uivnav} rather
than a study of whether the per-frame metric predicts them. Our own
preliminary closed-loop experiments in that domain~\cite{scuba2026}, summarized in
Sec.~\ref{sec:intro}, motivate this study. The
disconnect appeared over missions lasting tens of seconds on a simple
detector-plus-controller stack, which raised the question of whether it
would persist, close, or widen on learned policies over journeys lasting
minutes in driving.

\section{Benchmark Design}
\label{sec:methods}

Open-loop evaluation remains widely used in autonomous driving because it is far cheaper. Closed-loop evaluation of a single route in our setup costs 35 to 260 minutes of wall clock, while open-loop scoring of the same frames needs only a model forward pass per frame, with no simulator in the loop. Practitioners therefore use open-loop evaluation as a fast development proxy for corruption robustness sweeps and ablations. \textbf{The key research question} we seek to answer is: \textit{does the per-frame, open-loop response of a driving policy to camera corruption predict the change in its closed-loop mission outcome?} The follow-on question, at a finer granularity, is when the proxy is a trustworthy shortcut, and when it overestimates or underestimates mission success.

We organize the study around \textbf{two questions}.
\begin{itemize}[leftmargin=*,itemsep=2pt,topsep=2pt]
  \item \textbf{Q1 (primary).} Does the severity ordering seen in the open-loop metric appear in closed-loop Driving Score, for the same policy under the same corruption realizations?
  \item \textbf{Q2 (exploratory).} Where the closed-loop outcome does vary, does the variation follow the corruption condition or the route? The route grouping used for this question was chosen after the results were in (Sec.~\ref{sec:routes}), so we treat its answer as a hypothesis.
\end{itemize}

\subsection{Closed-Loop Evaluation Harness}
\label{sec:harness}

All closed-loop evaluation runs on CARLA 0.9.15~\cite{dosovitskiy2017carla}, headless with GPU rendering (Vulkan, with \verb|VK_ICD_FILENAMES| pinned to the NVIDIA driver to prevent llvmpipe fallback), under the Bench2Drive evaluation harness~\cite{jia2024bench2drive} used unmodified. The evaluator loads a route, spawns its scenarios, steps the simulator in synchronous fixed-delta ticks, calls the agent once per tick with sensor data, applies the returned control, and computes the official metrics at completion.

The evaluation loop, scenarios, scoring, and route definitions are all standardized~\cite{jia2024bench2drive, zhang2026bench2drive}. The results therefore do not depend on a custom evaluation setting.

\subsection{Corruption Injection}
\label{sec:injection}

\noindent\textbf{Injection point.}
We isolate the path from camera image quality to mission outcome, so that any change in DS can be attributed to the corrupted camera input rather than to altered dynamics or altered scoring. Corruption is applied inside the agent wrapper, \textbf{after} CARLA renders the camera image and \textbf{before} the model consumes it. The three model-facing cameras are corrupted in their BGR channels while the BEV input is left untouched. Physics, control, actuation, scenario logic, and scoring are all unmodified. This mirrors the injection design of our prior underwater study~\cite{scuba2026}, in which the degradation sat between render and detection.

This design corrupts the camera channels only, while DriveMoE also receives vehicle state such as speed and the target waypoints from the route plan. These inputs stay clean, in the closed-loop runs and in the open-loop replay alike. Our statements therefore concern the complete policy under camera corruption. They do not isolate the robustness of its visual pathway, and robustness to camera corruption does not imply robustness to perception degradation in general.

\medskip
\noindent\textbf{Perturbations and severities.}
We use four perturbation families (Tab.~\ref{tab:families}), each at three severities, plus a clean baseline, giving 13 conditions in total. The severities use the ImageNet-C parameterization~\cite{hendrycks2019benchmarking} at levels 1, 3, and 5, reported throughout as s1, s2, and s3.
We enforce identical corruption realizations across runs and across models, which is what makes the matched-pair comparison between DriveMoE and TCP on the same route and condition exact. This is achieved by seeding the per-frame corruption from \verb|sha256(corruption,| \verb|severity,| \verb|route_id,| \verb|frame_idx)|.

\begin{table}[t]
  \centering\footnotesize
  \begin{tabular}{@{}lp{0.62\linewidth}@{}}
    \toprule
    Family & Rationale for inclusion \\
    \midrule
    Gaussian noise & Sensor noise, canonical in corruption benchmarks \\
    Motion blur & Vehicle motion, physically motivated for a moving platform \\
    Fog & Atmospheric occlusion, the driving-relevant visibility case \\
    Brightness & Illumination change, stands in for night and glare conditions \\
    \bottomrule
  \end{tabular}
  \caption{\textbf{Corruption families.} Each is applied at ImageNet-C severities 1, 3, and 5~\cite{hendrycks2019benchmarking}.}
  \label{tab:families}
   \vspace{-1.5em}
\end{table}

\subsection{Driving Models}
\label{sec:models}

We evaluate two models, DriveMoE~\cite{yang2026drivemoe} and TCP~\cite{wu2022trajectory}. DriveMoE represents the current state of the art while TCP is a simple and agile baseline; the two have very different architectures, which is a deliberate choice that lets us see whether the findings depend on the architecture.

\medskip
\noindent\textbf{DriveMoE}~\cite{yang2026drivemoe} is a sparse mixture-of-experts vision-language-action model and is considered the current frontier for VLA models in autonomous driving, as borne out by its evaluation on the Bench2Drive closed-loop CARLA benchmark~\cite{jia2024bench2drive}. It demonstrated strong performance on complex, reactive long-tail scenarios while maintaining high real-time efficiency, which makes it a suitable target for injected perturbations.

\medskip
\noindent\textbf{TCP} (Trajectory-guided Control Prediction)~\cite{wu2022trajectory} is the primary vision-only end-to-end baseline integrated into the Bench2Drive evaluation and training suite. Unlike perception-heavy models such as UniAD~\cite{hu2023uniad} or VAD~\cite{jiang2023vad}, which ingest full multi-view camera rigs and perform explicit 3D BEV or vector mapping, TCP operates with minimal sensor overhead, a front-camera focus plus CAN-bus ego state, on a lightweight CNN. Prior end-to-end models generally adopted one of two paradigms, each with a distinct drawback. Under \textbf{planned trajectory plus controller}, the model outputs future spatial waypoints and a downstream low-level controller such as a PID tracks them. Under \textbf{direct control prediction}, the model outputs control signals (steer, throttle, brake) directly; this is reactive and fast, but lacks explicit geometric foresight and struggles with temporal consistency. TCP resolves the division by coupling both paradigms, a trajectory branch and a multi-step control branch, into a unified dual-branch architecture.

\subsection{Driving Routes}
\label{sec:routes}

We use the 10-route Bench2Drive Dev10 subset~\cite{jia2024bench2drive}, spanning 10 distinct scenario types including parking exit, pedestrian crossing, static cut-in, side-lane hazards, construction, and yield-to-emergency. Route lengths range from 72.7 to 135.6\,m, with a mean of 108.1\,m. These are short scenario clips, each isolating one interaction, and do not represent extended drives. The game-time budget scales with route length, roughly 200\,s for a 76\,m route. Weather is pinned to ClearNoon for every experiment, so that the only visual perturbation present is the one we inject.

\medskip
\noindent\textbf{Route strata.}
The stratification in Tab.~\ref{tab:strata_def} emerged from the data: it was not fixed before the runs, and we use it as a descriptive grouping throughout the analysis. One question we checked in passing is whether route length has any bearing on DS. It does not: the Spearman coefficient between route length and DS variance is only $-0.08$. Route length has no discriminative power in this set. The routes whose scores vary are those with interactions, such as collision avoidance, overtaking and detours, and lane merges and changes.

\begin{table}[t]
  \centering\footnotesize
  \begin{tabular}{@{}lp{0.30\linewidth}p{0.30\linewidth}@{}}
    \toprule
    Stratum & Routes & Behavior \\
    \midrule
    Parking / static & 3514, 3255, 26405, 28198 & Score 70 or 100 in every condition; no dose response \\
    Interaction-dense & 2091, 25381, 25424, 25378, 27494, 17569 & Produce nearly all sub-100 scores; junction turns, side-lane hazards, construction, yield-to-emergency \\
    \bottomrule
  \end{tabular}
  \caption{\textbf{Route strata.} Assigned by scenario class after the runs; used as a descriptive grouping in Sec.~\ref{sec:results}.}
  \label{tab:strata_def}
  \vspace{-1.5em}
\end{table}

\subsection{Evaluation Metrics}
\label{sec:openloop}

\noindent\textbf{Open-loop metric.} For the open-loop axis, we measure how far corruption moves the model's prediction from its own prediction on the clean frame: the mean $L_2$ distance between corresponding predicted waypoints, in meters, and the change in the steering command. Both are zero when corruption leaves the output unchanged, and for both a lower value means the corrupted prediction stays closer to the clean one. This is a measure of \emph{sensitivity}. It is not an error against an expert trajectory or a safety reference: the clean prediction may itself be imperfect, and a displaced prediction may be just as safe. We use it because it needs no ground truth for the corrupted frame and can be computed on exactly the frames the policy saw in closed loop. Since the steering change orders the conditions in the same way as the waypoint distance (supplement, Tab.~\ref{tab:supp_openloop}), we report only the waypoint distance in the main text.

We first capture camera frames from clean closed-loop runs, one pass per route, 539 frames over the ten routes. Offline, with no simulator involved, each saved frame is replayed through DriveMoE once clean and once for each of the 12 perturbation-by-severity combinations, using the identical per-frame deterministic seeding as the closed-loop runs. This ensures the open-loop and closed-loop results are comparable: same model, same frames, same output head, same corruption realizations. Open-loop values for route 25378 are missing in five conditions, which leaves 6,298 frame evaluations and 115 of the 120 corrupted (route, condition) cells with both measurements. The alternative we considered and rejected was DriveBench-style perception question answering~\cite{xie2025drivebench}, which requires a separate evaluation stack and introduces a confound from the differing task.

\medskip
\noindent\textbf{Closed-loop metrics.} For closed-loop evaluation, we report Route Completion (RC), infraction penalties, and Driving Score (DS), the product of route completion and the infraction penalty multiplier. A run terminates in one of three states. \emph{Completed} is the success case, in which the agent finished the route within the game-time budget; note that this does not imply a clean run, since a route can accumulate infraction penalties and still reach the Completed state. \emph{Agent blocked} is a failure in which the vehicle stopped moving and stayed stopped. \emph{TickRuntime} is a failure in which the route exhausted its game-time budget, computed as a multiple of the leaderboard total duration. A fourth case, failure of the simulation infrastructure itself, is handled by automatically retrying a failed run up to three times; under this setup we observed no instance of infrastructure failure.

\subsection{Statistical Treatment}
\label{sec:stats}

The unit of analysis is the route. For each corrupted condition we take the ten per-route differences in DS against that route's own clean run. This removes route difficulty as a nuisance variable, which matters because the spread across routes within a condition (SD 19 to 32) is larger than any difference between condition means. We report the mean paired difference with a 95\% confidence interval from the $t$ distribution with 9 degrees of freedom, and a Wilcoxon signed-rank test.

Each (route, condition) cell was run once, so the intervals contain the run-to-run variation of simulator and policy together with the route-to-route variation in the response to corruption, and they cannot separate the two. We state the resolution of the design instead. With the pooled standard deviation of the paired differences, 23.1 points, a paired $t$ test at $\alpha=0.05$ has 80\% power only for a true mean change of about 23 points. To measure run-to-run variation directly we repeated the clean condition five times on three routes; corrupted conditions were not repeated. Where we report ``no detectable change'' below, it should be read with this resolution in mind. It is not a test of equivalence, and no equivalence margin was fixed in advance.

\section{Evaluation}
\label{sec:results}

\subsection{Implementation and Experimental Setup}
All closed-loop runs use Bench2Drive on CARLA 0.9.15 in ClearNoon, one run per (route, condition) cell, 13 conditions (clean plus four corruptions at three severities) on 10 routes, 130 runs in total. Routes split by scenario class into six interaction-dense routes (2091, 25381, 25424, 25378, 27494, 17569) and the remaining parking or static routes. For the compute, we ran on eight A100 80GB GPUs, and one CARLA server plus one agent was pinned to each GPU. Regarding the sensor rate, DriveMoE inference runs at approximately 0.445 Hz wall-clock on an idle A100 (sim-to-wall ratio $0.015$ to $0.02\times$). Because Bench2Drive evaluation is synchronous fixed-delta, the simulator waits for the agent and simulation time advances a fixed step per tick regardless of wall-clock inference cost. Effective sensor rate is therefore constant across all conditions and cannot confound cross-condition comparison.

\subsection{DriveMoE: Open-Loop Sensitivity and Closed-Loop Outcome}
\label{sec:drivemoe}

\begin{figure*}[t]
  \centering
  \includegraphics[width=0.98\textwidth]{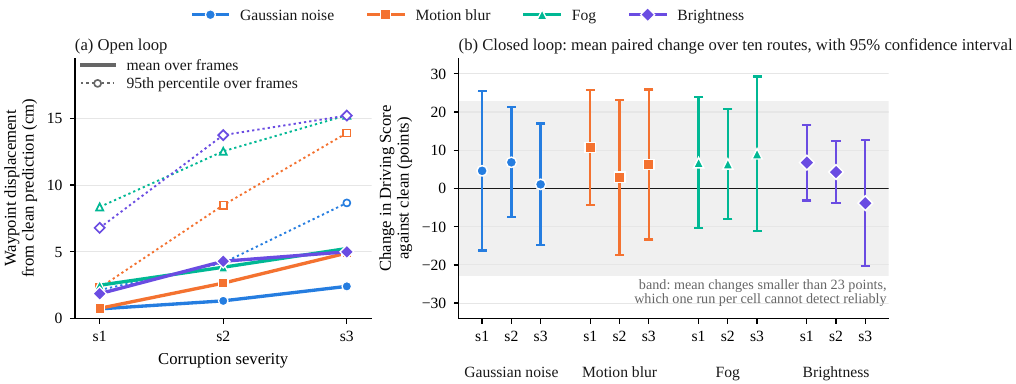}
  \caption{\textbf{DriveMoE under four camera corruptions at three severities.} (a) Open-loop sensitivity: displacement of the predicted waypoints from the clean prediction, in centimeters, as the mean over frames (solid) and the 95th percentile (dotted). (b) Closed-loop outcome: mean paired change in Driving Score against each route's clean run, with 95\% confidence intervals over the ten routes. The gray band marks mean changes below about 23 points, which the design has less than 80\% power to detect. Open-loop sensitivity rises with severity in every family. No closed-loop interval excludes zero.}
  \label{fig:main}
\end{figure*}

\begin{table}[t]
  \centering
  \resizebox{\linewidth}{!}{%
  \begin{tabular}{@{}lcccccc@{}}
    \toprule
     & \multicolumn{2}{c}{Open loop (cm)} & \multicolumn{4}{c}{Closed loop (Driving Score)} \\
    \cmidrule(lr){2-3}\cmidrule(l){4-7}
    Condition & Mean & p95 & DS & $\Delta$DS & 95\% CI & $p$ \\
    \midrule
Clean & -- & -- & 72.23 & -- & -- & -- \\
\midrule
Gaussian noise s1 & 0.71 & 2.13 & 76.85 & $+4.61$ & $[-16.2,\,+25.5]$ & 0.69 \\
Gaussian noise s2 & 1.31 & 4.16 & 79.07 & $+6.84$ & $[-7.6,\,+21.2]$ & 0.50 \\
Gaussian noise s3 & 2.40 & 8.66 & 73.30 & $+1.06$ & $[-14.8,\,+17.0]$ & 0.88 \\
\midrule
Motion blur s1 & 0.75 & 2.30 & 82.96 & $+10.73$ & $[-4.4,\,+25.8]$ & 0.25 \\
Motion blur s2 & 2.65 & 8.50 & 75.18 & $+2.95$ & $[-17.3,\,+23.2]$ & 0.84 \\
Motion blur s3 & 4.90 & 13.91 & 78.50 & $+6.27$ & $[-13.4,\,+25.9]$ & 0.75 \\
\midrule
Fog s1 & 2.49 & 8.36 & 78.98 & $+6.74$ & $[-10.4,\,+23.8]$ & 0.69 \\
Fog s2 & 3.84 & 12.54 & 78.63 & $+6.40$ & $[-8.1,\,+20.9]$ & 1.00 \\
Fog s3 & 5.24 & 15.24 & 81.30 & $+9.07$ & $[-11.1,\,+29.3]$ & 0.50 \\
\midrule
Brightness s1 & 1.85 & 6.79 & 78.98 & $+6.75$ & $[-3.2,\,+16.7]$ & 0.25 \\
Brightness s2 & 4.29 & 13.75 & 76.52 & $+4.28$ & $[-3.9,\,+12.4]$ & 0.50 \\
Brightness s3 & 4.99 & 15.22 & 68.38 & $-3.85$ & $[-20.3,\,+12.6]$ & 0.75 \\
    \bottomrule
  \end{tabular}}
  \caption{\textbf{DriveMoE by condition.} Open loop: waypoint displacement from the clean prediction, mean and 95th percentile over frames. Closed loop: mean Driving Score over ten routes, mean paired difference from each route's clean run ($\Delta$DS) with its 95\% confidence interval ($t$, 9 degrees of freedom), and the Wilcoxon signed-rank $p$.}
  \label{tab:main}
\end{table}

\noindent\textbf{The open-loop response is ordered by severity and small in physical units.}
Corruption reaches the model's output (Tab.~\ref{tab:main}, Fig.~\ref{fig:main}a). Mean waypoint displacement from the clean prediction rises with severity in every corruption family, by a factor of 2.1 (fog) to 6.5 (motion blur) between s1 and s3. Across all twelve conditions it runs from 0.71\,cm (Gaussian noise s1) to 5.24\,cm (fog s3), a 7.4$\times$ range that mixes families and severities and should not be read as a severity effect. The shift is not driven by a tail of extreme frames: the 95th-percentile displacement rises with the mean, from 2.1 to 15.2\,cm. The ordering also holds route by route, in 37 of the 38 route-family pairs with more than one severity (supplement, Tab.~\ref{tab:supp_openloop_cells}). The largest mean for a single (route, condition) cell is 10.4\,cm, on route 25381 under fog s3.

These are small numbers for a vehicle in a lane a few meters wide, and the scale matters for how the closed-loop result should be read. A relative presentation hides it: if the same values are plotted as agreement with the clean prediction and the worst condition is set to zero, the sweep runs from 86\% down to 0\% (Sec.~\ref{sec:supp_tables}), which looks like collapse although the predictions have moved by a few centimeters on average.

\medskip
\noindent\textbf{Closed-loop Driving Score shows no detectable change.}
The clean baseline scores 72.23 (SE 8.94); DriveMoE's paper reports a close 74.22~\cite{yang2026drivemoe}, which gives us confidence that our experimental harness has not affected the correctness of the evaluation. The twelve corrupted conditions score between 68.38 (brightness s3) and 82.96 (motion blur s1), and eleven of them score above clean. The mean paired differences from clean run from $-3.85$ to $+10.73$ points (Tab.~\ref{tab:main}, Fig.~\ref{fig:main}b). No confidence interval excludes zero, and no Wilcoxon signed-rank test is significant (all $p$ between 0.25 and 1.00). There is no trend with severity either: the mean within-route slope of DS per severity level, pooled over the four families, is $+0.7$ points (95\% CI $-3.5$ to $+5.0$); for single families it lies between $-1.4$ (brightness) and $+2.7$ (fog), and every interval contains zero. Pooling the twelve corrupted conditions for each route gives a mean change of $+5.2$ points (95\% CI $-7.1$ to $+17.4$).

\medskip
\noindent\textbf{What the design can and cannot resolve.}
These intervals are wide: their half-widths run from 8 to 21 points, and with one run per cell the design has 80\% power only for a mean change of about 23 points (Sec.~\ref{sec:stats}). The data rule out a large average loss: the pooled interval excludes a mean drop of more than about 7 points over these conditions and routes. For single conditions they say less: seven of the twelve intervals still admit a loss of ten points, and three a loss of fifteen. They do not show that DriveMoE is robust to these corruptions. The apparent gain under corruption needs the same caution. Eleven conditions score above clean largely because the clean run of route 25381 in the main grid scored 36, below all five repeated clean runs on that route (Tab.~\ref{tab:variance}). If that one score is replaced by the mean of the six clean runs, the clean baseline moves from 72.2 to 75.6, nine conditions lie above it and three below, and the differences run from $-7.2$ to $+7.4$.

\begin{table}[t]
  \centering\footnotesize\setlength{\tabcolsep}{4pt}
  \begin{tabular}{@{}llcccccc@{}}
    \toprule
    Route & Stratum & Reps & Mean & SD & Min & Max & Grid \\
    \midrule
3255 & parking / static & 5 & 100.0 & 0.0 & 100 & 100 & 100 \\
25378 & interaction-dense & 5 & 70.0 & 0.0 & 70 & 70 & 70 \\
25381 & interaction-dense & 5 & 76.0 & 21.9 & 60 & 100 & 36 \\
    \bottomrule
  \end{tabular}
  \caption{\textbf{Repeated clean runs.} Five repetitions of the clean condition on three routes. ``Grid'' is the score of the clean run of that route in the main grid.}
  \label{tab:variance}
\end{table}

\medskip
\noindent\textbf{Run-to-run variation.}
Table~\ref{tab:variance} lists the repeated clean runs. Routes 3255 and 25378 return the same score in all five repetitions. Route 25381 does not: its five repetitions range from 60 to 100 (SD 21.9), and together with the grid run its clean scores span 64 points on identical input. Its twelve corrupted runs take the values 36 (twice), 60 (three times) and 100 (seven times). All three values also occur among its clean runs, and the corrupted mean of 79.3 lies inside the clean range. On this route, then, the spread between conditions is no larger than the spread between repetitions of a single condition. The standard deviation of its repetitions also exceeds the 14.6-point spread of condition means over the whole grid. We did not repeat corrupted conditions, so we cannot say whether corruption shifts the distribution of outcomes on routes like this one.

\medskip
\noindent\textbf{Per-cell relationship.}
Joining the two axes per (route, condition) cell gives 115 cells with both measurements. Over these cells the correlation between open-loop displacement and the change in DS is Pearson $r=+0.04$ ($p=0.66$) and Spearman $\rho=-0.09$ ($p=0.34$). Cells from one route are not independent; resampling routes gives a 95\% interval for $r$ of about $-0.25$ to $+0.26$. After each route's mean is removed from both variables the correlation is $-0.15$, in the direction a useful proxy would show but not distinguishable from zero here. The correlation is also near zero within the interaction-dense routes ($r=+0.02$, 67 cells) and within the static routes ($r=-0.01$, 48 cells).

\begin{figure*}[t]
\noindent\begin{minipage}[c]{0.44\linewidth}
\centering
\includegraphics[width=\textwidth]{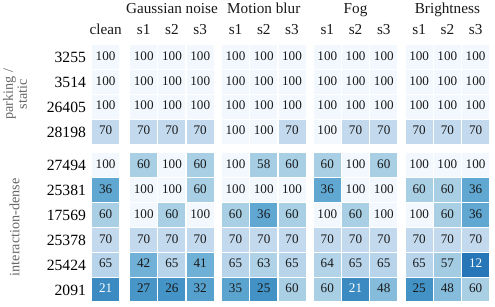}
\caption{\textbf{Driving Score of every run}: ten routes by 13 conditions, one run per cell. Darker cells are lower scores. The four parking and static routes score 70 or 100 everywhere. Route 25381 moves between 36, 60 and 100 with no relation to severity.}
\label{fig:route-condition-grid}
\end{minipage}
\hfill
\begin{minipage}[c]{0.53\linewidth}
\centering
\includegraphics[width=\textwidth,trim=0 0 0 24,clip]{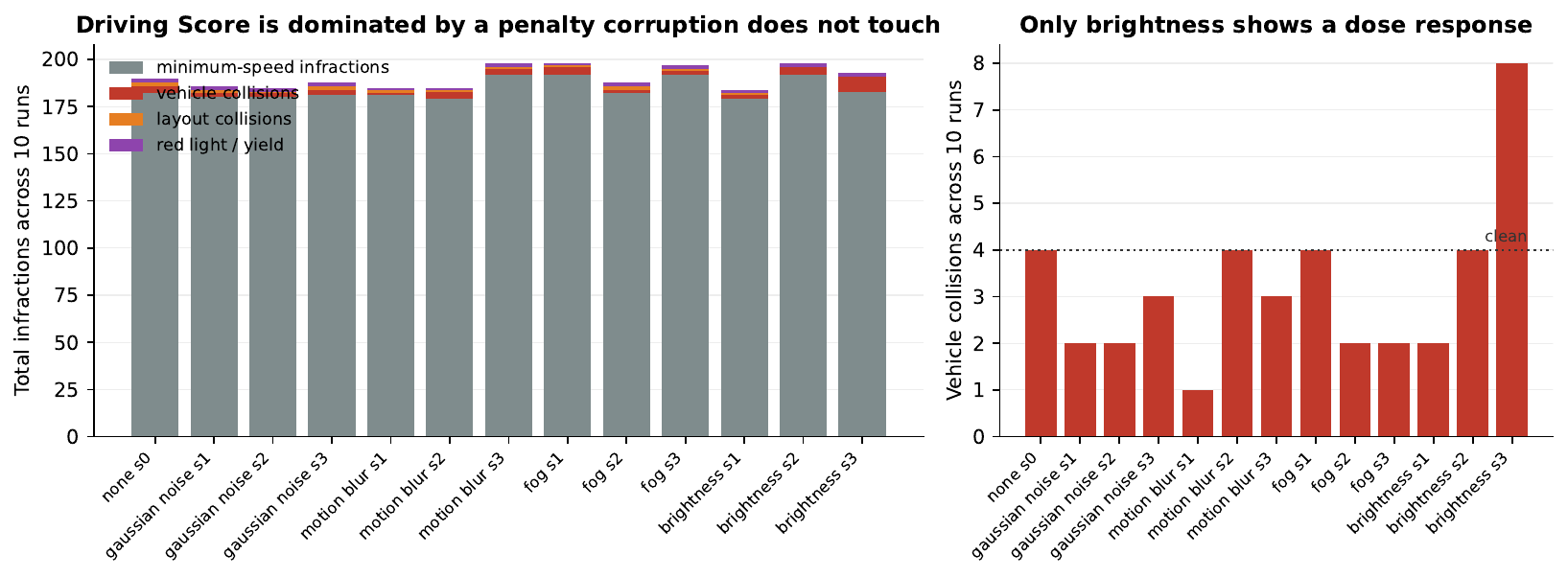}
\caption{\textbf{Infractions by condition}, summed over the ten runs. Left: all categories. Right: vehicle collisions. Minimum-speed infractions dominate every condition and do not vary with severity. Vehicle collisions rise with severity only under brightness.}
\label{fig:infraction-composition}
\end{minipage}
\end{figure*}

\medskip
\noindent\textbf{Outcome follows the route.}
Figure~\ref{fig:route-condition-grid} shows the DS of every run. The rows differ widely, while within a row the columns differ little. Route identity accounts for 61\% of the variance in DS over the 130 runs and the corruption condition for 2\%. The rest, about 36\%, is route-by-condition variation, which with one run per cell cannot be separated from run-to-run noise. The four parking and static routes score 70 or 100 in every condition, so nearly all between-condition movement comes from the six interaction-dense routes, whose condition means range from 52.3 (brightness s3) to 73.8 (fog s3) against 58.7 clean. Because this grouping was made after the runs (Sec.~\ref{sec:routes}), we read it as a pointer to where a corruption study should look; whether scenario class controls the effect of corruption remains untested.

\medskip
\noindent\textbf{What Driving Score is measuring.}
The infraction records add a second view (Fig.~\ref{fig:infraction-composition}; supplement, Tab.~\ref{tab:supp_infractions}). Minimum-speed infractions number 179 to 192 per condition, by far the most frequent category, and do not vary with corruption. Vehicle collisions are the only category that moves with severity, and only under brightness (2, 4, 8 across s1 to s3 against a clean count of 4); every other family shows counts of 1 to 4 with no ordering. Pedestrian collisions, route deviations, and vehicle-blocked events are zero in every condition. With ten runs per condition the brightness pattern is only a lead to follow up. It does show how a composite score can stay flat while a safety-relevant count moves.

\subsection{TCP: Open-Loop Sensitivity and Closed-Loop Outcome}
\label{sec:tcp}

\begin{figure*}[t]
\centering
\includegraphics[width=0.80\textwidth,trim=0 40 0 62,clip]{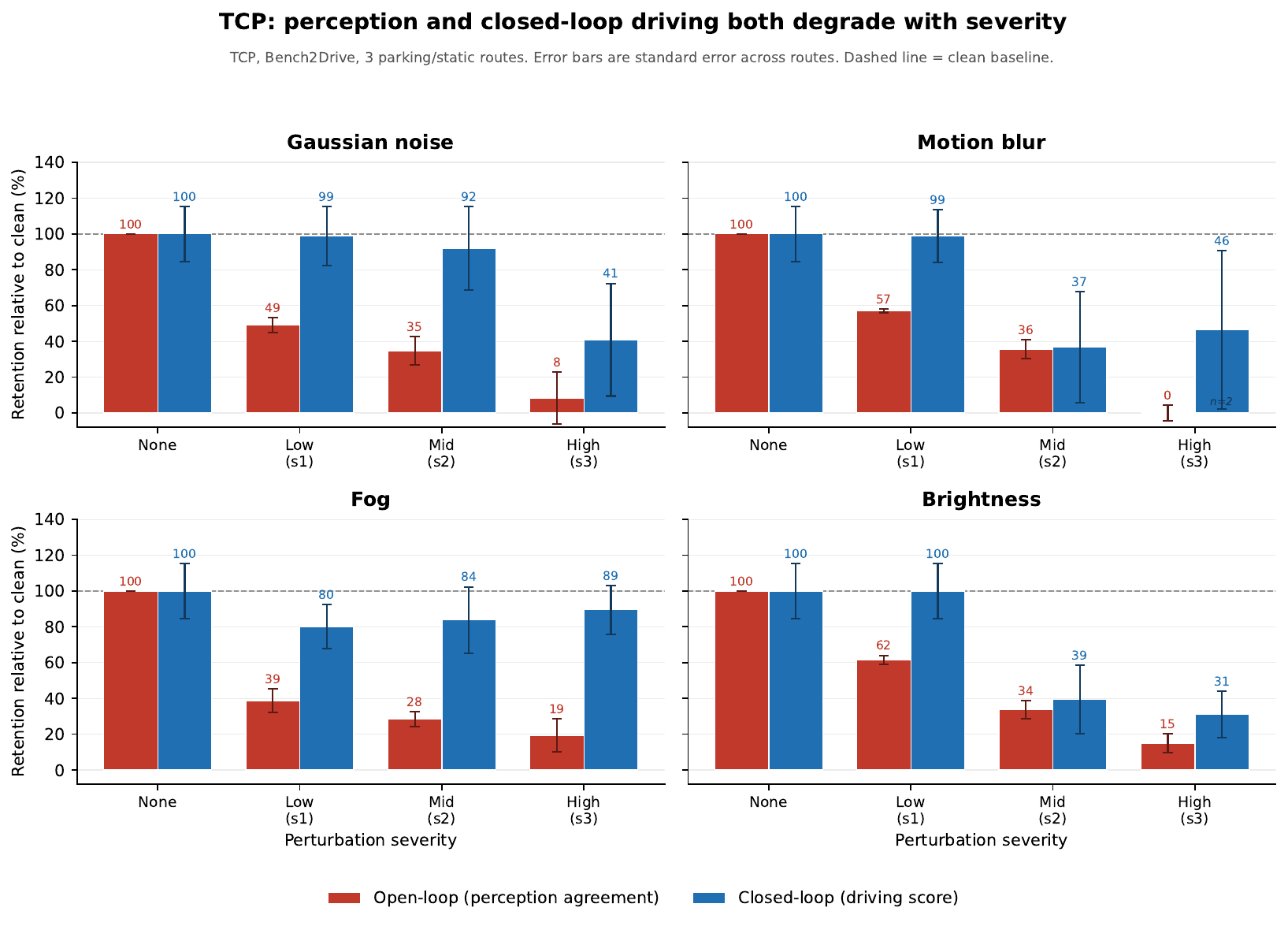}
\caption{\textbf{TCP on three parking and static routes}, as retention relative to clean (100\% = clean), for four perturbations at three severities. Blue: closed-loop Driving Score divided by its clean value. Red: open-loop agreement, $100\,(1-d/d_{\max})$, where $d$ is the mean waypoint displacement of a condition and $d_{\max}$ the largest condition mean, so the worst condition is 0\% by construction. Error bars are standard errors across routes; motion blur s3 has two routes.}
\label{fig:tcp-paired-open-closed-loops}
\end{figure*}

We repeat the comparison for the much simpler TCP model on the three parking and static routes 3514, 3255 and 26405 (Fig.~\ref{fig:tcp-paired-open-closed-loops}). We restrict it to these routes because TCP is at its floor on the interaction-dense route for which we have its runs across conditions: on route 2091 it scores 17.21 in six of seven conditions, clean included, and 18.52 in the seventh, so it fails at the same point regardless of input and has no clean performance for corruption to take away.

Under identical corruption realizations, TCP's mean waypoint displacement runs from 0.47 to 1.22\,m against DriveMoE's 0.007 to 0.052\,m, so TCP's smallest condition mean is about nine times DriveMoE's largest. Its closed-loop score falls at the highest severity in three of the four families. The mean DS over the three routes is 86.7 clean, against 35.5 under Gaussian noise s3, 26.9 under brightness s3 and 40.3 under motion blur s3 (two routes); fog s3 gives 77.6. DriveMoE scores 100 on every one of these cells. A policy whose predictions move by half a meter or more loses Driving Score, and a policy whose predictions move by a few centimeters does not, as far as this design can tell. Two policies and three routes do not make a threshold. They do suggest that the absolute scale of the open-loop response, and not its ordering, is the property that carries information about the drive.

Over all 22 matched (route, corruption, severity) cells for which both models were run, sharing the same corruption realization through the common seeding, DriveMoE scores at or above TCP in 21, with three ties and a mean difference of $+33.5$ points (Wilcoxon signed-rank $p=0.0013$; supplement, Tab.~\ref{tab:supp_tcp}). The cells come from five routes and are not independent, so the test describes these routes and should not be generalized beyond them. The single inversion, route 25381 under brightness s3 (TCP 100, DriveMoE 36), falls on the route with the largest run-to-run variation.

\medskip
\noindent\textbf{Additional results.} The supplement shows the corruptions at every severity on one frame and gives the per-condition and per-run tables.

\section{Discussion and Limitations}
\label{sec:conclusion}

We compared open-loop and closed-loop evaluation of the same driving policy under identical camera corruptions. The data support three statements. First, the open-loop response of DriveMoE is ordered by severity in every corruption family and is small in physical units. Second, closed-loop Driving Score shows no change that this design can detect, where the design has 80\% power for a mean change of about 23 points and bounds the pooled loss at about 7. Third, a second policy whose smallest open-loop response is about nine times DriveMoE's largest does lose Driving Score under the same corruptions. The data do not support the statement that DriveMoE is robust to visual degradation, and we do not make it.

We see three candidate explanations for why centimeter-scale changes in prediction might leave the outcome unchanged, and have tested none of them. The first is feedback: a closed-loop policy observes the consequence of each action and plans again at every tick, so a small per-frame error need not accumulate. The second is the clean auxiliary input: vehicle state, the route plan and the BEV input were not corrupted, and the policy may lean on them. They were equally clean in the open-loop replay, so this would explain a small open-loop response as much as a stable closed-loop score, and it cannot explain a gap between the two. The third is routing: DriveMoE selects camera views and skill experts per frame and may route around a degraded view. We present no analysis of its routing decisions under corruption, so this remains a conjecture. Separating the three needs corruption of the auxiliary inputs, an analysis of routing under corruption, and repeated runs.

Considered alongside our preliminary findings in underwater visual navigation~\cite{scuba2026}, the two studies differ in how the discrepancy shows up. Underwater, degradation moved both the per-frame metric and the mission outcome, and the two disagreed in both directions. In driving, the per-frame metric moves in an orderly way and the outcome of a state-of-the-art model (DriveMoE) does not move measurably, while that of a simpler model (TCP) trends down. In neither study did the per-frame number predict the outcome of the mission.

\medskip
\noindent\textbf{Limitations.}
The primary grid is one run per cell, so separating a corruption effect from the stochasticity we measure in Sec.~\ref{sec:results} would need repeated seeds; the repeated clean runs quantify that noise but do not remove it, and no corrupted condition was repeated. The study has ten routes, and the grouping into static and interaction-dense routes was made after the fact; a larger route set with scenario categories fixed in advance is needed to test whether scenario type governs the effect of corruption. The open-loop metric is the change from the model's own clean prediction. It measures sensitivity, so our conclusions concern corruption-induced prediction change and say nothing about open-loop driving quality in general. The severities are ImageNet-C levels 1, 3 and 5. They were chosen for comparability with corruption benchmarks and were not calibrated to the driving task, and for DriveMoE they move predictions by centimeters; we have not tested a severity range strong enough to degrade its driving, so the open-loop and closed-loop orderings are compared only in a regime where the closed-loop outcome barely moves. The TCP results show that the same severities are strong enough to degrade another policy. Corruption is applied to the camera channels only, so a policy that leans on uncorrupted inputs (\eg odometry) would appear robust here for reasons unrelated to vision. The cross-model comparison rests on two policies, and TCP's open-loop analysis on three static routes. The routes are short scenario clips of 72.7 to 135.6\,m, each isolating a single interaction, so the planning horizon over which perception errors might compound is not probed. All runs use a single, close-to-ideal weather condition and four corruption families. These boundaries point to a concrete protocol: before a corruption effect, or its absence, is claimed from an open-loop sweep, it should be checked closed loop on interaction-dense scenarios, with enough repeated seeds to clear the policy's own variance floor, and reported alongside the open-loop number in physical units.

\medskip
\noindent\textbf{Acknowledgments.}
This line of work was inspired by the first author's summer in the autonomous underwater vehicle course of the MIT Beaver Works Summer Institute (BWSI).

{
\small
\bibliographystyle{ieeenat_fullname}
\bibliography{main}
}

\clearpage
\setcounter{section}{0}\setcounter{figure}{0}\setcounter{table}{0}
\renewcommand{\thesection}{\Alph{section}}
\renewcommand{\thefigure}{S\arabic{figure}}
\renewcommand{\thetable}{S\arabic{table}}
\renewcommand{\theHsection}{supp.\Alph{section}}
\renewcommand{\theHfigure}{supp.\arabic{figure}}
\renewcommand{\theHtable}{supp.\arabic{table}}

\setcounter{dbltopnumber}{4}\setcounter{topnumber}{3}\setcounter{totalnumber}{6}
\renewcommand{\dbltopfraction}{0.95}\renewcommand{\topfraction}{0.9}\renewcommand{\textfraction}{0.05}
\renewcommand{\dblfloatpagefraction}{0.6}\renewcommand{\floatpagefraction}{0.6}

\twocolumn[{\centering\Large\bf Supplementary Material\par\vspace{1.5em}}]

\noindent This supplement contains the material referred to in the main paper: the corruption gallery (Sec.~\ref{sec:supp_gallery}), the per-condition and per-run tables behind the main-paper figures (Sec.~\ref{sec:supp_tables}), and practical implications (Sec.~\ref{sec:supp_implications}).

We use numbers (\eg, Sec.\ 1) to refer to the main paper and capital letters (\eg, Sec.\ A) to refer to this supplement.

\section{Corruption Gallery}
\label{sec:supp_gallery}

\begin{figure*}[t]
  \centering
  \includegraphics[width=0.9\linewidth]{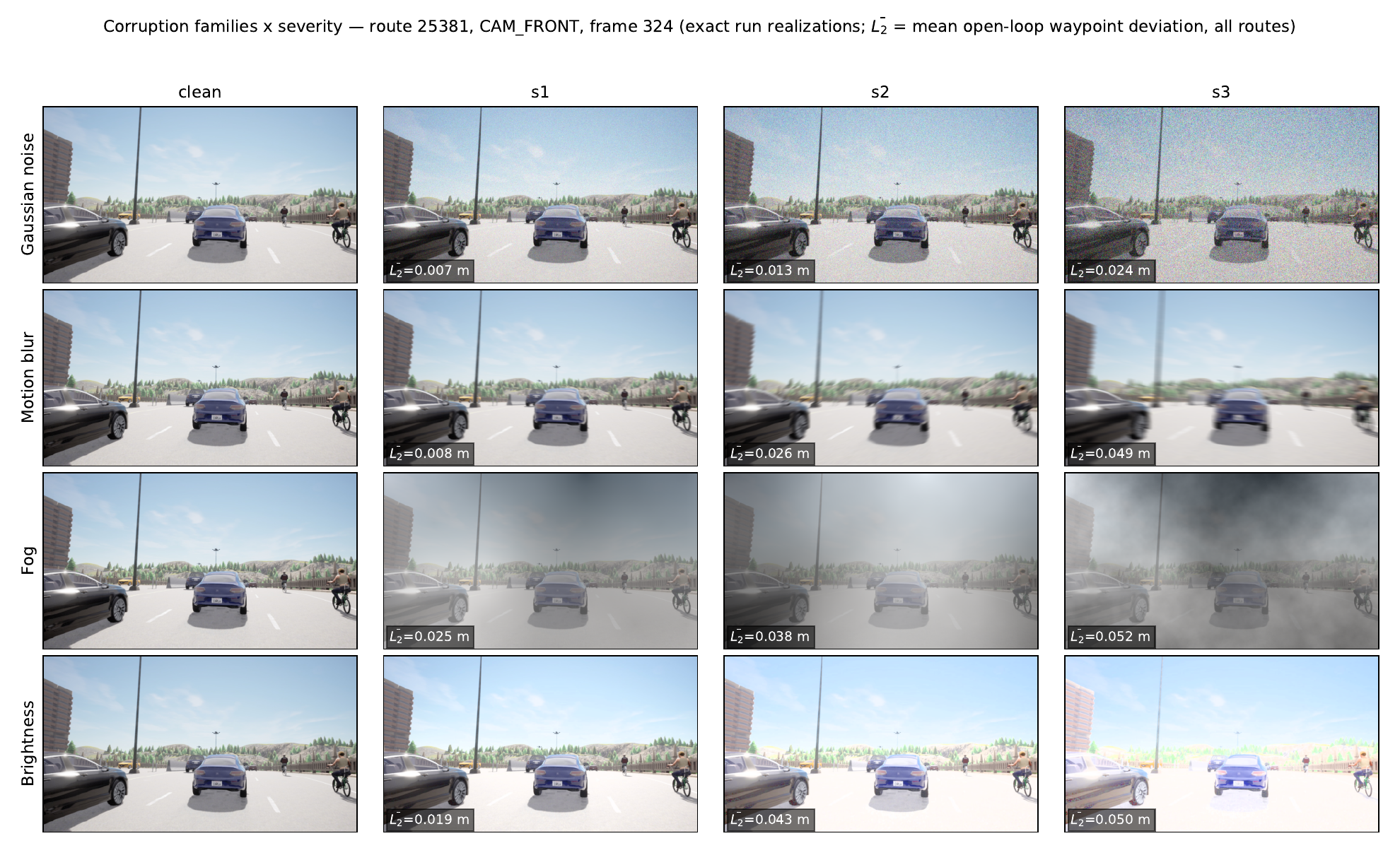}
  \caption{\textbf{The corruption suite on one frame for the front camera for DriveMoE under sunny condition.} Rows: Gaussian noise, motion blur, fog, brightness. Columns: clean, s1, s2, s3. The value printed in each corrupted panel is the mean open-loop waypoint displacement of that condition over all routes, in meters.}
  \label{fig:supp_drivemoe_corruption_gallery}
\end{figure*}

Figure~\ref{fig:supp_drivemoe_corruption_gallery} shows for DriveMoE and sunny condition, one frame from the front camera of route 25381 under every condition of the grid: clean, then the four families at severities s1, s2, and s3 (for the leftmost column, the clean images, all four rows are obviously identical). Parameters follow ImageNet-C~\cite{hendrycks2019benchmarking} at levels 1, 3, and 5. These are the exact frames that the driving controller (DriveMoE in this case) received, captured after injection inside the agent wrapper. A side-by-side video of one interaction-dense route under clean input and fog s3 is available at \url{https://streamable.com/wvjxbq}. The corrupted feed is heavily degraded while the vehicle tracks the lane and completes the route. The clip is hosted externally for file-size reasons and is supporting illustration only; no claim in the paper depends on it.

\section{Reproducibility Goal: Full Per-Condition and Per-Run Results}
\label{sec:supp_tables}

This section gives the data behind the main-paper figures, so that the summary statistics there can be recomputed.

\medskip
\noindent\textbf{Closed-loop grid.} Table~\ref{tab:supp_cells} lists the Driving Score of every run of the DriveMoE grid (130 runs), the data plotted in main-paper Fig.~\ref{fig:route-condition-grid} and the source of every paired difference in main-paper Tab.~\ref{tab:main}. Table~\ref{tab:corruption_robustness} summarizes Driving Score and Route Completion by condition, and Table~\ref{tab:stratified_ds_results} gives the same grid split by route stratum. The interaction routes are 2091, 25381, 25424, 25378, 27494 and 17569, and the parking and static routes are 3514, 3255, 26405 and 28198.

\medskip
\noindent\textbf{Open-loop displacement.} Table~\ref{tab:supp_openloop} extends main-paper Tab.~\ref{tab:main} with the details of the open-loop metrics, including the distribution of the change in steering. The steering change is monotone in severity within every family, like the waypoint $L_2$. Table~\ref{tab:supp_openloop_cells} gives the waypoint displacement for every route and condition.

\medskip
\noindent\textbf{Normalized presentation.} Robustness sweeps are often drawn as retention relative to clean. For a displacement this needs a reference for total loss, and one choice is to set the worst condition to zero: agreement $=100\,(1-d/d_{\max})$, with $d$ the mean displacement of a condition (main-paper Tab.~\ref{tab:main}) and $d_{\max}$ the largest condition mean. For DriveMoE this agreement is 86\%, 75\% and 54\% for Gaussian noise s1 to s3, 86\%, 50\% and 6\% for motion blur, 53\%, 27\% and 0\% for fog, and 65\%, 18\% and 5\% for brightness, while the retention of closed-loop Driving Score stays between 94.7\% and 114.8\% of clean. The numbers are those of main-paper Fig.~\ref{fig:main} in another unit, and the 0\% is a property of the normalization. Main-paper Fig.~\ref{fig:tcp-paired-open-closed-loops} uses this normalization for TCP.

\medskip
\noindent\textbf{Route-level correlation.} Table~\ref{tab:supp_correlation_openloop_closedloop} reports the correlation between per-cell open-loop displacement and the change in closed-loop Driving Score, overall and by stratum. This is the 115-cell analysis of the main paper. For DriveMoE, the correlation between the two sets of metrics is weak.

\medskip
\noindent\textbf{Infractions.} Table~\ref{tab:supp_infractions} gives infraction counts by category and condition, the source of main-paper Fig.~\ref{fig:infraction-composition}.

\medskip
\noindent\textbf{Matched DriveMoE and TCP cells.} Table~\ref{tab:supp_tcp} lists the 22 matched cells behind the comparison in main-paper Sec.~\ref{sec:tcp}.

\begin{table*}[t]
\centering
\caption{Driving Score of every run of the DriveMoE grid (ten routes, 13 conditions, one run per cell, ClearNoon). GN: Gaussian noise; MB: motion blur; Br: brightness. The first four routes are the parking and static routes. The last row is the condition mean.}
\label{tab:supp_cells}
\resizebox{0.92\linewidth}{!}{%
\begin{tabular}{lccccccccccccc}
\toprule
\textbf{Route} & \textbf{Clean} & \textbf{GN s1} & \textbf{GN s2} & \textbf{GN s3} & \textbf{MB s1} & \textbf{MB s2} & \textbf{MB s3} & \textbf{Fog s1} & \textbf{Fog s2} & \textbf{Fog s3} & \textbf{Br s1} & \textbf{Br s2} & \textbf{Br s3} \\
\midrule
3255 & 100 & 100 & 100 & 100 & 100 & 100 & 100 & 100 & 100 & 100 & 100 & 100 & 100 \\
3514 & 100 & 100 & 100 & 100 & 100 & 100 & 100 & 100 & 100 & 100 & 100 & 100 & 100 \\
26405 & 100 & 100 & 100 & 100 & 100 & 100 & 100 & 100 & 100 & 100 & 100 & 100 & 100 \\
28198 & 70 & 70 & 70 & 70 & 100 & 100 & 70 & 100 & 70 & 70 & 70 & 70 & 70 \\
\midrule
27494 & 100 & 60 & 100 & 60 & 100 & 58.45 & 60 & 60 & 100 & 60 & 100 & 100 & 100 \\
25381 & 36 & 100 & 100 & 60 & 100 & 100 & 100 & 36 & 100 & 100 & 60 & 60 & 36 \\
17569 & 60 & 100 & 60 & 100 & 60 & 36 & 60 & 100 & 60 & 100 & 100 & 60 & 36 \\
25378 & 70 & 70 & 70 & 70 & 70 & 70 & 70 & 70 & 70 & 70 & 70 & 70 & 70 \\
25424 & 65 & 41.85 & 65 & 41.05 & 65 & 62.55 & 65 & 63.77 & 65 & 65 & 65 & 57.17 & 11.84 \\
2091 & 21.33 & 26.60 & 25.72 & 31.92 & 34.58 & 24.83 & 60 & 60 & 21.33 & 48 & 24.83 & 48 & 60 \\
\midrule
Mean & 72.23 & 76.85 & 79.07 & 73.30 & 82.96 & 75.18 & 78.50 & 78.98 & 78.63 & 81.30 & 78.98 & 76.52 & 68.38 \\
\bottomrule
\end{tabular}}
\end{table*}

\begin{table*}[t]
\centering
\caption{DriveMoE closed-loop results by condition, all routes. The full primary grid, 130 runs, 13 conditions at $n = 10$ routes each, ClearNoon.}
\label{tab:corruption_robustness}
\resizebox{0.8\linewidth}{!}{%
\begin{tabular}{lccccccccc}
\toprule
\textbf{Condition} & \textbf{Runs} & \textbf{Routes} & \textbf{DS Mean} & \textbf{DS SD} & \textbf{DS SE} & \textbf{DS Min} & \textbf{Min Route} & \textbf{DS Max} & \textbf{RC Mean} \\
\midrule
Clean & 10 & 10 & 72.23 & 28.29 & 8.94 & 21.33 & 2091  & 100.0 & 95.47 \\
\midrule
Gaussian noise s1 & 10 & 10 & 76.85 & 27.50 & 8.70 & 26.60 & 2091  & 100.0 & 94.43 \\
Gaussian noise s2 & 10 & 10 & 79.07 & 25.31 & 8.00 & 25.72 & 2091  & 100.0 & 94.29 \\
Gaussian noise s3 & 10 & 10 & 73.30 & 25.78 & 8.15 & 31.92 & 2091  & 100.0 & 95.32 \\
\midrule
Motion blur s1 & 10 & 10 & 82.96 & 23.81 & 7.53 & 34.58 & 2091  & 100.0 & 95.32 \\
Motion blur s2 & 10 & 10 & 75.18 & 29.09 & 9.20 & 24.83 & 2091  & 100.0 & 94.14 \\
Motion blur s3 & 10 & 10 & 78.50 & 18.86 & 5.97 & 60.00 & 2091  & 100.0 & 100.0 \\
\midrule
Fog s1 & 10 & 10 & 78.98 & 23.78 & 7.52 & 36.00 & 25381 & 100.0 & 100.0 \\
Fog s2 & 10 & 10 & 78.63 & 26.35 & 8.33 & 21.33 & 2091  & 100.0 & 95.47 \\
Fog s3 & 10 & 10 & 81.30 & 20.63 & 6.53 & 48.00 & 2091  & 100.0 & 100.0 \\
\midrule
Brightness s1 & 10 & 10 & 78.98 & 25.51 & 8.07 & 24.83 & 2091  & 100.0 & 94.14 \\
Brightness s2 & 10 & 10 & 76.52 & 21.14 & 6.69 & 48.00 & 2091  & 100.0 & 100.0 \\
Brightness s3 & 10 & 10 & 68.38 & 32.26 & 10.20 & 11.84 & 25424 & 100.0 & 95.67 \\
\bottomrule
\end{tabular}%
}
\end{table*}

\begin{table*}[t]
\centering
\caption{DriveMoE closed-loop results by route stratum.
The same grid as Table~\ref{tab:corruption_robustness} split by scenario class. Parking and static routes saturate near 100 regardless of condition and therefore contribute little information about corruption; nearly all outcome variance lives in the six interaction-dense routes. The split was made after the runs.
}
\label{tab:stratified_ds_results}
\resizebox{0.7\linewidth}{!}{%
\begin{tabular}{llcccccc}
\toprule
\textbf{Condition} & \textbf{Stratum} & \textbf{Runs} & \textbf{DS Mean} & \textbf{DS SD} & \textbf{DS Min} & \textbf{DS Max} & \textbf{Success} \\
\midrule
Clean & interaction & 6 & 58.72 & 27.52 & 21.33 & 100.0 & 0.833 \\
Gaussian noise s1 & interaction & 6 & 66.41 & 29.99 & 26.60 & 100.0 & 0.833 \\
Gaussian noise s2 & interaction & 6 & 70.12 & 27.88 & 25.72 & 100.0 & 0.833 \\
Gaussian noise s3 & interaction & 6 & 60.50 & 23.86 & 31.92 & 100.0 & 0.833 \\
Motion blur s1 & interaction & 6 & 71.60 & 25.16 & 34.58 & 100.0 & 0.833 \\
Motion blur s2 & interaction & 6 & 58.64 & 26.50 & 24.83 & 100.0 & 0.833 \\
Motion blur s3 & interaction & 6 & 69.17 & 15.63 & 60.00 & 100.0 & 1.000 \\
Fog s1 & interaction & 6 & 64.96 & 20.70 & 36.00 & 100.0 & 1.000 \\
Fog s2 & interaction & 6 & 69.39 & 29.30 & 21.33 & 100.0 & 0.833 \\
Fog s3 & interaction & 6 & 73.83 & 21.54 & 48.00 & 100.0 & 1.000 \\
Brightness s1 & interaction & 6 & 69.97 & 28.16 & 24.83 & 100.0 & 0.833 \\
Brightness s2 & interaction & 6 & 65.86 & 18.14 & 48.00 & 100.0 & 1.000 \\
Brightness s3 & interaction & 6 & 52.31 & 31.04 & 11.84 & 100.0 & 0.833 \\
\midrule
Clean & static      & 4 & 92.50 & 15.00 & 70.00 & 100.0 & 1.000 \\
Gaussian noise s1 & static      & 4 & 92.50 & 15.00 & 70.00 & 100.0 & 1.000 \\
Gaussian noise s2 & static      & 4 & 92.50 & 15.00 & 70.00 & 100.0 & 1.000 \\
Gaussian noise s3 & static      & 4 & 92.50 & 15.00 & 70.00 & 100.0 & 1.000 \\
Motion blur s1 & static      & 4 & 100.0 & 0.00  & 100.0 & 100.0 & 1.000 \\
Motion blur s2 & static      & 4 & 100.0 & 0.00  & 100.0 & 100.0 & 1.000 \\
Motion blur s3 & static      & 4 & 92.50 & 15.00 & 70.00 & 100.0 & 1.000 \\
Fog s1 & static      & 4 & 100.0 & 0.00  & 100.0 & 100.0 & 1.000 \\
Fog s2 & static      & 4 & 92.50 & 15.00 & 70.00 & 100.0 & 1.000 \\
Fog s3 & static      & 4 & 92.50 & 15.00 & 70.00 & 100.0 & 1.000 \\
Brightness s1 & static      & 4 & 92.50 & 15.00 & 70.00 & 100.0 & 1.000 \\
Brightness s2 & static      & 4 & 92.50 & 15.00 & 70.00 & 100.0 & 1.000 \\
Brightness s3 & static      & 4 & 92.50 & 15.00 & 70.00 & 100.0 & 1.000 \\
\bottomrule
\end{tabular}%
}
\end{table*}

\begin{table*}[t]
\centering
\caption{DriveMoE open-loop results by condition. The metrics are the displacement of the predicted waypoints ($L_2$, in meters) and the change in the steering command, both measured against the model's prediction on the clean frame.}
\label{tab:supp_openloop}
\resizebox{0.8\linewidth}{!}{%
\begin{tabular}{lcccccccc}
\toprule
\textbf{Condition} & \textbf{Frames} & \textbf{Routes} & \textbf{$L_2$ Mean} & \textbf{$L_2$ SD} & \textbf{$L_2$ Median} & \textbf{$L_2$ p95} & \textbf{Steer Mean} & \textbf{Steer SD} \\
\midrule
Gaussian noise s1 & 539 & 10 & 0.00712 & 0.00815 & 0.00434 & 0.02130 & 0.00249 & 0.00391 \\
Gaussian noise s2 & 539 & 10 & 0.01315 & 0.01533 & 0.00860 & 0.04164 & 0.00499 & 0.00926 \\
Gaussian noise s3 & 505 & 9  & 0.02404 & 0.02769 & 0.01488 & 0.08664 & 0.01061 & 0.01706 \\
\midrule
Motion blur s1 & 505 & 9  & 0.00754 & 0.00918 & 0.00476 & 0.02296 & 0.00237 & 0.00338 \\
Motion blur s2 & 505 & 9  & 0.02646 & 0.02945 & 0.01645 & 0.08498 & 0.00898 & 0.01131 \\
Motion blur s3 & 539 & 10 & 0.04902 & 0.04865 & 0.03551 & 0.13909 & 0.01738 & 0.02707 \\
\midrule
Fog s1 & 505 & 9  & 0.02488 & 0.02657 & 0.01480 & 0.08359 & 0.00980 & 0.01487 \\
Fog s2 & 505 & 9  & 0.03839 & 0.04379 & 0.02352 & 0.12540 & 0.01611 & 0.02577 \\
Fog s3 & 539 & 10 & 0.05242 & 0.05559 & 0.03295 & 0.15244 & 0.02296 & 0.04038 \\
\midrule
Brightness s1 & 539 & 10 & 0.01853 & 0.02426 & 0.01014 & 0.06792 & 0.00674 & 0.01166 \\
Brightness s2 & 539 & 10 & 0.04287 & 0.04832 & 0.02662 & 0.13754 & 0.01553 & 0.02062 \\
Brightness s3 & 539 & 10 & 0.04994 & 0.05458 & 0.03160 & 0.15221 & 0.01781 & 0.02225 \\
\bottomrule
\end{tabular}%
}
\end{table*}

\begin{table*}[t]
\centering
\caption{Open-loop waypoint displacement from the clean prediction for every route and condition, in centimeters (mean over the route's frames). ``--'' marks the five cells of route 25378 with no open-loop value.}
\label{tab:supp_openloop_cells}
\resizebox{0.92\linewidth}{!}{%
\begin{tabular}{lccccccccccccc}
\toprule
\textbf{Route} & \textbf{Frames} & \textbf{GN s1} & \textbf{GN s2} & \textbf{GN s3} & \textbf{MB s1} & \textbf{MB s2} & \textbf{MB s3} & \textbf{Fog s1} & \textbf{Fog s2} & \textbf{Fog s3} & \textbf{Br s1} & \textbf{Br s2} & \textbf{Br s3} \\
\midrule
3255 & 90 & 0.47 & 0.78 & 1.44 & 0.63 & 2.61 & 6.05 & 1.78 & 3.33 & 3.88 & 1.10 & 2.15 & 2.44 \\
3514 & 59 & 0.34 & 0.69 & 1.10 & 0.39 & 1.66 & 2.56 & 1.10 & 1.60 & 2.07 & 1.03 & 2.11 & 2.86 \\
26405 & 52 & 0.66 & 1.17 & 2.09 & 0.80 & 2.15 & 4.42 & 2.63 & 3.47 & 4.55 & 0.98 & 4.34 & 4.23 \\
28198 & 36 & 0.72 & 1.81 & 3.20 & 1.21 & 2.56 & 4.28 & 3.41 & 4.33 & 5.32 & 1.33 & 6.35 & 7.22 \\
\midrule
27494 & 63 & 0.58 & 1.25 & 2.14 & 0.77 & 2.81 & 4.32 & 2.64 & 4.01 & 5.42 & 1.87 & 3.57 & 4.97 \\
25381 & 76 & 1.03 & 1.95 & 4.42 & 0.85 & 3.89 & 7.90 & 3.93 & 6.75 & 10.36 & 3.74 & 5.88 & 6.44 \\
17569 & 42 & 1.01 & 1.47 & 2.14 & 1.13 & 2.80 & 4.47 & 2.26 & 3.43 & 3.74 & 1.70 & 6.90 & 9.25 \\
25378 & 34 & 1.34 & 2.04 & -- & -- & -- & 4.50 & -- & -- & 7.40 & 4.39 & 9.40 & 9.87 \\
25424 & 47 & 0.84 & 1.49 & 3.52 & 0.73 & 2.90 & 4.99 & 3.03 & 4.12 & 5.58 & 1.73 & 4.15 & 4.65 \\
2091 & 40 & 0.46 & 1.10 & 1.73 & 0.50 & 1.83 & 2.88 & 1.75 & 2.66 & 3.15 & 0.90 & 1.53 & 1.96 \\
\bottomrule
\end{tabular}}
\end{table*}

\begin{table}[t]
\centering
\caption{DriveMoE correlation between per-cell open-loop displacement and the change in closed-loop Driving Score against the route's clean run.}
\label{tab:supp_correlation_openloop_closedloop}
\resizebox{\columnwidth}{!}{%
\begin{tabular}{lccccc}
\toprule
\textbf{Subset} & \textbf{$n$ cells} & \textbf{Pearson $r$} & \textbf{$p$} & \textbf{Spearman $\rho$} & \textbf{$p$} \\
\midrule
All routes               & 115 & $+0.041$ & 0.660 & $-0.090$ & 0.338 \\
Interaction-dense routes &  67 & $+0.017$ & 0.894 & $-0.129$ & 0.299 \\
Parking / static routes  &  48 & $-0.008$ & 0.958 & $+0.047$ & 0.753 \\
\bottomrule
\end{tabular}%
}
\end{table}

\begin{table*}[t]
\centering
\caption{DriveMoE infraction modes by perturbation type and severity.
Aggregate infraction counts across the 10 runs of each condition, extracted from the per-run infraction records. Minimum-speed infractions are by far the most frequent category and essentially constant across conditions. Vehicle collisions are the only category that moves with severity, and only for brightness.
}
\label{tab:supp_infractions}
\resizebox{0.82\linewidth}{!}{%
\begin{tabular}{lccccccc}
\toprule
\textbf{Condition} & \textbf{Runs} & \textbf{Vehicle coll.} & \textbf{Layout coll.} & \textbf{Min speed} & \textbf{Yield emerg.} & \textbf{Red light} & \textbf{Incomplete} \\
\midrule
Clean & 10 & 4 & 2 & 182 & 1 & 1 & 1 \\
\midrule
Gaussian noise s1 & 10 & 2 & 2 & 180 & 1 & 1 & 1 \\
Gaussian noise s2 & 10 & 2 & 1 & 180 & 1 & 1 & 1 \\
Gaussian noise s3 & 10 & 3 & 2 & 181 & 1 & 1 & 1 \\
\midrule
Motion blur s1 & 10 & 1 & 2 & 181 & 1 & 0 & 1 \\
Motion blur s2 & 10 & 4 & 1 & 179 & 1 & 0 & 1 \\
Motion blur s3 & 10 & 3 & 1 & 192 & 1 & 1 & 0 \\
\midrule
Fog s1 & 10 & 4 & 1 & 192 & 1 & 0 & 0 \\
Fog s2 & 10 & 2 & 2 & 182 & 1 & 1 & 1 \\
Fog s3 & 10 & 2 & 1 & 192 & 1 & 1 & 0 \\
\midrule
Brightness s1 & 10 & 2 & 1 & 179 & 1 & 1 & 1 \\
Brightness s2 & 10 & 4 & 0 & 192 & 1 & 1 & 0 \\
Brightness s3 & 10 & 8 & 0 & 183 & 1 & 1 & 1 \\
\bottomrule
\end{tabular}%
}
\end{table*}

\begin{table}[t]
\centering
\caption{The 22 matched cells of DriveMoE and TCP: same route, corruption family, severity and corruption realization. Diff.\ is DriveMoE minus TCP.}
\label{tab:supp_tcp}
\resizebox{\columnwidth}{!}{%
\begin{tabular}{llccc}
\toprule
\textbf{Route} & \textbf{Condition} & \textbf{DriveMoE} & \textbf{TCP} & \textbf{Diff.} \\
\midrule
2091 & Brightness s2 & 48.00 & 17.21 & $+30.79$ \\
2091 & Fog s1 & 60.00 & 17.21 & $+42.79$ \\
2091 & Gaussian noise s1 & 26.60 & 18.52 & $+8.08$ \\
2091 & Gaussian noise s3 & 31.92 & 17.21 & $+14.71$ \\
2091 & Motion blur s1 & 34.58 & 17.21 & $+17.37$ \\
2091 & Motion blur s3 & 60.00 & 17.21 & $+42.79$ \\
2091 & Clean & 21.33 & 17.21 & $+4.12$ \\
\midrule
25381 & Brightness s3 & 36.00 & 100.00 & $-64.00$ \\
\midrule
3255 & Brightness s3 & 100.00 & 38.52 & $+61.48$ \\
3255 & Fog s3 & 100.00 & 72.68 & $+27.32$ \\
3255 & Gaussian noise s3 & 100.00 & 15.46 & $+84.54$ \\
3255 & Motion blur s3 & 100.00 & 78.65 & $+21.35$ \\
3255 & Clean & 100.00 & 100.00 & $0.00$ \\
\midrule
3514 & Brightness s3 & 100.00 & 37.91 & $+62.09$ \\
3514 & Fog s3 & 100.00 & 60.00 & $+40.00$ \\
3514 & Gaussian noise s3 & 100.00 & 1.60 & $+98.40$ \\
3514 & Motion blur s3 & 100.00 & 1.86 & $+98.14$ \\
3514 & Clean & 100.00 & 60.00 & $+40.00$ \\
\midrule
26405 & Brightness s3 & 100.00 & 4.36 & $+95.64$ \\
26405 & Fog s3 & 100.00 & 100.00 & $0.00$ \\
26405 & Gaussian noise s3 & 100.00 & 89.39 & $+10.61$ \\
26405 & Clean & 100.00 & 100.00 & $0.00$ \\
\bottomrule
\end{tabular}}
\end{table}

\section{Practical Implications for Driving Robustness Evaluation}
\label{sec:supp_implications}

This section draws out the practical implications of our findings for anyone building or using a corruption benchmark.

\medskip
\noindent\textbf{Open-loop sweeps remain useful, as a model diagnostic.}
The orderly rise of waypoint displacement with severity shows that per-frame scoring detects corruption reliably and cheaply. What it measures is the sensitivity of the policy's output to its input, which is a well-defined and reproducible quantity. It should be reported as such, in physical units, and not as a proxy for route outcome. A team sweeping a new corruption family can use open-loop deviation to rank severities and to detect regressions between checkpoints; it should not use it to claim that a policy is safe or unsafe to drive under that corruption.

\medskip
\noindent\textbf{Route selection determines whether a corruption study can find anything.}
Four of our ten routes scored 70 or 100 under all 13 conditions. On those routes the score did not respond to any condition, so they carry little information about corruption and dilute the aggregate. A closed-loop corruption benchmark should draw on interaction-dense scenarios, and should report results stratified by scenario class rather than pooled. Bench2Drive's scenario taxonomy already supports this. Our own grouping (main-paper Tab.~\ref{tab:strata_def}) was made after the runs; a new study should fix it in advance.

\medskip
\noindent\textbf{Measure the variance floor before the effect.}
Repeated clean runs on one interaction route spanned 60 to 100 Driving Score points on bit-identical input. A corruption effect smaller than the policy's own repeat variance is undetectable with one run per cell. Our design had 80\% power only for mean changes of about 23 points, larger than any condition mean difference we observed. Before running a corruption grid, one should run the clean baseline several times on each route and report the spread; corruption conditions should then be run with enough seeds to place the effect above that floor.

\medskip
\noindent\textbf{Composite scores can hide the effect being sought.}
The infraction record in this setup was dominated by minimum-speed infractions, at 179 to 192 per condition and unaffected by corruption. The one infraction that responded to corruption, vehicle collisions under brightness, was too rare to move the composite. When the question is corruption robustness, infraction counts by category should be reported alongside the composite, since the composite can stay flat while a safety-relevant sub-metric moves.

\medskip
\noindent\textbf{Compare models on matched cells.}
The clearest contrast in the study was between DriveMoE and TCP on 22 exactly matched (route, corruption, severity) cells, sharing the same corruption realization through deterministic per-frame seeding. Cross-model robustness claims should be made on matched cells with shared seeds, not on independently sampled runs, because route and seed variance otherwise dominates the comparison.

\medskip
\noindent\textbf{Open questions.}
The routes in our experiments are short scenario clips, which leaves open whether perception errors compound over longer drives. All experiments use a single weather condition. Our perturbations are limited to the camera stream, whereas real-world degradation may affect several sensing modalities at once. The Bench2Drive harness and CARLA can be extended along each of these lines.

\end{document}